\documentclass[10pt]{article}

\usepackage[preprint]{tmlr}     %

\usepackage{amsmath,amsfonts,bm}

\def\eqref#1{equation~\ref{#1}}

\def\1{\bm{1}}

\DeclareMathAlphabet{\mathsfit}{\encodingdefault}{\sfdefault}{m}{sl}
\SetMathAlphabet{\mathsfit}{bold}{\encodingdefault}{\sfdefault}{bx}{n}

\usepackage[utf8]{inputenc}
\usepackage[T1]{fontenc}
\usepackage{url}
\usepackage{nicefrac}
\usepackage{microtype}
\usepackage{subcaption}
\usepackage{enumitem}
\usepackage{graphicx}
\usepackage{float}
\usepackage{amsmath,amssymb,amsthm}
\usepackage{booktabs}
\usepackage{multirow}
\usepackage[table]{xcolor}
\usepackage{colortbl}
\usepackage{pgfplots}
\pgfplotsset{compat=1.17}
\usepackage{tcolorbox}
\tcbuselibrary{breakable}
\usepackage{alphalph}
\usepackage{hyperref}

\definecolor{accent}{HTML}{1F4E79}
\definecolor{accentlight}{HTML}{DCE9F5}
\definecolor{good}{HTML}{1B6B3A}
\definecolor{goodlight}{HTML}{DFF0E4}
\definecolor{bad}{HTML}{9B2226}
\definecolor{badlight}{HTML}{FAE3E3}
\definecolor{greylight}{HTML}{EEF0F2}
\definecolor{rowtint}{HTML}{F2F5F8}
\definecolor{rulegrey}{HTML}{7A8794}
\definecolor{openc}{HTML}{8A5A00}
\definecolor{openlight}{HTML}{FDF1D8}
\definecolor{dsaltrow}{RGB}{255,241,224}
\definecolor{headrow}{RGB}{60,80,120}

\hypersetup{colorlinks=true,linkcolor=accent,citecolor=accent,urlcolor=accent}

\newcommand{\yes}{\textcolor{green!55!black}{$\checkmark$}}
\newcommand{\no}{\textcolor{red!65!black}{$\times$}}

\newtheorem{theorem}{Theorem}
\newtheorem{proposition}[theorem]{Proposition}
\newtheorem{lemma}[theorem]{Lemma}

\theoremstyle{definition}

\newtheorem{remark}{Remark}

\definecolor{thmlight}{HTML}{EEF6FD}
\definecolor{thmframe}{HTML}{9CC3E6}
\tcbset{thmbox/.style={colback=thmlight,colframe=thmframe,boxrule=0.5pt,arc=2pt,left=6pt,right=6pt,top=3pt,
  bottom=3pt,before skip=8pt,after skip=8pt,breakable}}
\tcolorboxenvironment{theorem}{thmbox}
\tcolorboxenvironment{proposition}{thmbox}
\tcolorboxenvironment{lemma}{thmbox}
\tcolorboxenvironment{corollary}{thmbox}
\tcolorboxenvironment{definition}{thmbox}
\tcolorboxenvironment{remark}{thmbox}

\newtcolorbox{keybox}{colback=accentlight,colframe=accent,boxrule=0.6pt,arc=2pt,left=6pt,right=6pt,top=4pt,bottom=4pt}
\newtcolorbox{openprob}{colback=openlight,colframe=openc,boxrule=0.6pt,arc=2pt,left=6pt,right=6pt,top=4pt,bottom=4pt}

\title{DSALT: Sparse Attention with Adaptive Windows and Content-Selected Landmarks}

\author{%
  Leonardo Cofone \\
  Independent Researcher \\
  Trento, Italy \\
  \texttt{leonardo.cofone5@gmail.com}
}

\begin{document}

\maketitle
\begin{abstract}
Sparse attention lets a language model read long contexts at near-linear cost, but each design must decide which distant tokens a query can reach. We propose \textbf{DSALT} (Dynamic Sparse Attention with Landmark Tokens). Each token attends to a local window whose size it predicts, plus a few distant landmark tokens chosen by a score built from their value and hidden-state norms. A custom Triton kernel computes attention only on this support, at a cost of $\mathcal{O}((\bar w+k)d)$ per token instead of $\mathcal{O}(Ld)$. We train dense attention, DSALT, a sliding window and a fixed-stride sparse Transformer from scratch at $4096$ tokens, up to $48$ layers, and graft them into Qwen2.5-3B. At the training length DSALT costs $1$ to $3\%$ in perplexity in the models trained from scratch. At $131{,}072$ tokens it reaches $23.9$ against $79.6$ for dense attention on the $48$-layer model (three seeds). With the whole-sequence selection used in the kernel, it runs $3.6$ to $7.3\times$ faster than FlashAttention at that length and up to $2.5\times$ slower at $4096$ tokens. The sliding window degrades almost as little ($25.8$ on a single seed), so much of this gain is shared by restricted supports. A counterfactual test separates the sparse operators. When the distant context is replaced with unrelated text, the sliding window's predictions barely change, while DSALT's change by a small amount, about $3\%$ of its perplexity. DSALT therefore still depends on the distant context. We also measure every attention layer with the Dobrushin coefficient. Dense attention contracts in every model (mean $0.766$ over $48$ layers) while DSALT stays above $0.955$, a property of the operator that does not by itself predict long-context perplexity. The $48$-layer numbers use a causal landmark selection, within $2.3\%$ of the whole-sequence one.
\end{abstract}

\section{Introduction}
\label{sec:intro}
In a Transformer~\citep{vaswani2017attention}, each token updates itself by taking a weighted average of the tokens before it, at a cost that grows with the square of the context length. Sparse attention lowers this cost by letting each token read only part of the context. Every sparse design must then decide which distant tokens a query can still reach. Fixed patterns reach positions chosen in advance~\citep{child2019sparse,beltagy2020longformer,zaheer2020bigbird}, a sliding window reaches none of them directly, and recent trainable designs select blocks or keys by content~\citep{yuan2025nsa,lu2025moba,deepseek2025v32}.

\begin{figure}[H]
    \centering
    \includegraphics[width=\linewidth]{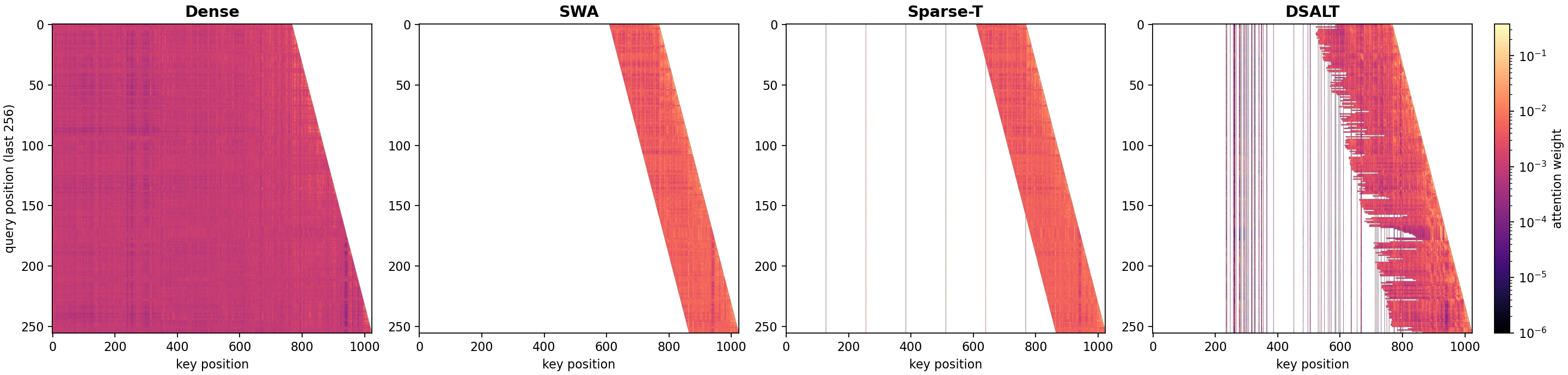}
    \caption{Measured attention patterns of the four trained $48$-layer models on the same real sequence of about $1{,}000$ tokens: head-averaged attention matrix of layer $24$, last $256$ query positions, shared log colour scale. Dense attention spreads weight over the whole prefix. The sliding window (SWA) keeps a local band. The fixed-stride sparse Transformer (Sparse-T) adds evenly spaced columns. DSALT combines an adaptive local band with landmark columns at irregular positions chosen by its content score.}
    \label{fig:patterns}
\end{figure}

DSALT combines two ingredients (Figure~\ref{fig:patterns}). Each token attends to a local window whose size it predicts from its own state, and to a small set of distant \emph{landmark} tokens selected by a content score built from their value and hidden-state norms. A custom Triton kernel computes attention only on this support, so the saving is real in wall-clock time. Each query reads about $4\%$ of a $4096$-token context and about $0.1\%$ of a $131{,}072$-token one.

We train dense attention, DSALT, a sliding window (SWA), and a fixed-stride sparse Transformer (Sparse-T) from scratch at $4096$ tokens, up to $48$ layers, and graft them into Qwen2.5-3B. At the training length DSALT is $1$ to $3\%$ behind dense attention in perplexity in the models trained from scratch, and $1\%$ ahead on the graft. From $16{,}384$ tokens the order reverses. At $131{,}072$ tokens DSALT reaches $23.9$ against $79.6$ on the $48$-layer model, with a landmark selection that uses only earlier tokens, and runs $3.6$ to $7.3\times$ faster than FlashAttention. The sliding window degrades almost as little ($25.8$ on a single seed), so much of this gain is shared by restricted supports in general.

What separates the sparse operators is whether they still depend on the distant context. We test this by replacing the distant context with text from another document. The sliding window's predictions barely change. DSALT's change by a small amount, while dense attention and Sparse-T are strongly disrupted.

The design follows a simple observation about softmax attention. A softmax never returns an exact zero, so a token at position $70{,}000$ gives some weight to an unrelated token at position $3$. When two tokens average over a large shared pool of earlier tokens, their outputs become more alike, and many layers repeat this pull; without the residual stream it ends in the rank collapse proved by \citet{dong2021attention}. The Dobrushin coefficient $\rho$ of an attention matrix measures how strongly one layer pulls tokens together ($\rho<1$ means the layer contracts). Dense attention has $\rho<1$ in every layer of every model we trained, with the lowest values in our deepest one (mean $\rho=0.766\pm0.004$ over $48$ layers and three seeds). Two DSALT tokens far apart share only the landmarks, and $\rho$ never falls below $0.955$. This property describes the operator but does not by itself predict long-context perplexity: Sparse-T has $\rho=0.970$ and still degrades more than DSALT.

\paragraph{Contributions.} (i) We introduce DSALT, an attention with an adaptive window and landmarks selected by content, with a kernel that runs at near-linear cost. (ii) Trained from scratch, it costs $1$ to $3\%$ in perplexity at the training length, and at $131{,}072$ tokens it is far ahead of dense attention, ahead of SWA by $1.5$ points and of Sparse-T by $5.7$ on the one seed where all four were trained, and $3.6$ to $7.3\times$ faster than FlashAttention. (iii) A counterfactual test shows that, among the sparse operators trained from scratch (the two controls on a single seed), DSALT is the only one that depends on the distant context by a small amount. (iv) Measured layer by layer with the Dobrushin coefficient, dense attention contracts in every model we trained, most strongly in the deepest (mean $0.766$ at $48$ layers), while DSALT stays close to $1$ (at least $0.955$).

\section{DSALT: Dynamic Sparse Attention with Landmark Tokens}
\label{sec:dsalt}
A causal attention head maps the token representations $X\in\mathbb{R}^{L\times d}$ to $PV$, where $V=XW^V$ and $P=\mathrm{softmax}(QK^\top/\sqrt{d_k}+M)$ with a causal mask $M$. Each row $P_i$ is a probability distribution over the positions $1,\dots,i$, and the output of token $i$ is the average $\sum_{m\le i}P_{im}V_m$. DSALT gives each token $i$ a support $\mathcal{A}(i)=\mathcal{W}(i)\cup\mathcal{L}(i)$, made of a local window and a few landmarks, and computes the softmax only over it.

\paragraph{Adaptive local window.}
\label{sec:adaptive-window}
Most of what a token needs is nearby, but how far back it should look depends on the token. Each token therefore predicts its own window size from its state at the previous layer,
\begin{equation}
    w(i) = N_{\min} + \Bigl\lfloor \sigma\bigl(f(x_i^{(l-1)})\bigr)\,(N_{\max} - N_{\min}) \Bigr\rfloor,
    \qquad
    \mathcal{W}(i) = \{\max(1,\, i - w(i)+1), \ldots, i\},
\end{equation}
with $f$ a learned linear map and $\sigma$ the sigmoid. During training the last $4$ keys at the window edge are weighted by a smooth function of the window size before the floor, so gradients reach $f$ (Appendix~\ref{app:dsalt-details}). This is close to the adaptive attention span of \citet{sukhbaatar2019adaptive}, who predict a span $S\,\sigma(v^\top x_t+b)$ for each head and soften the edge of the mask. Here one window is shared by the heads of a layer, bounded below by $N_{\min}$, and paired with landmarks.

\paragraph{Landmarks chosen by content.}
\label{sec:landmarks}
A window alone cannot see the distant past, so each token also attends to $k$ landmarks outside its window. A useful landmark should matter for the output, which in $\sum_jP_{ij}V_j$ means a large value vector. It should also carry a persistent representation, which means a large hidden state. Neither signal is reliable alone, since a token can have a large state and an inert value projection, or the reverse. DSALT scores each candidate $j$ with both,
\begin{equation}
    s_j^{(l,h)} =
    \alpha^{(l,h)}\, z\!\left(\|x_j W^V\|_2\right)
    + \bigl(1-\alpha^{(l,h)}\bigr)\, z\!\left(\|x_j\|_2\right),
\end{equation}
where $z(\cdot)$ standardizes over the candidates and $\alpha^{(l,h)}=\sigma(\tilde\alpha^{(l,h)})$ is learned per head and layer, initialized at $0.6$. The top-$k$ candidates form the landmark set, shared by all queries of the sequence. For query $i$, $\mathcal{L}(i)$ is the part of this set that precedes its window. Value norms also indicate token importance for KV-cache eviction~\citep{guo2024vatp}, and the two norms are not redundant when $W^V$ is anisotropic (Appendix~\ref{app:dsalt-details}). The landmarks appear at irregular positions that the model selects (Figure~\ref{fig:patterns}), unlike the fixed columns of static sparse patterns.

\paragraph{Causality of the selection.}
Our implementation selects the landmarks once per sequence and head. The standardization uses the whole sequence (in training, the whole packed micro-batch; Appendix~\ref{app:dsalt-details}), the top-$k$ is taken over all positions, and each query attends only to the selected landmarks that precede its window. A query never reads a later token. Which earlier tokens are available as landmarks, however, depends weakly on later tokens, through the standardization statistics and the competition for the $k$ slots. This whole-sequence selection is therefore not strictly causal: on a small randomly initialized model, changing the tokens after a position changes the logits before it. Leakage of later tokens can make a model look better under teacher-forced evaluation than it is~\citep{liu2026leakage}, so we also evaluate the trained models with a block-causal selection. The queries are split into blocks of $512$, and the landmarks of each block are selected only from the positions before it, with the standardization statistics of that prefix. The window is unchanged and the models are not retrained. With this selection the same test changes the earlier logits by exactly zero. On the three $48$-layer seeds the two selections agree within $0.6\%$ in perplexity up to $32{,}768$ tokens, within $1.2\%$ at $65{,}536$, and within $2.3\%$ at $131{,}072$ in the worst seed (means of $23.9$ block-causal and $23.5$ whole-sequence). Before running the comparison we fixed a rule: keep the whole-sequence numbers if the two selections agreed within $2\%$ at every length and seed, and report the block-causal ones otherwise. The largest difference is $2.3\%$, so the $48$-layer DSALT perplexities and counterfactual results of Section~\ref{sec:experiments} are block-causal. The $70$M and $0.3$B families, the graft, $\rho$ and the other per-layer statistics, and latency and memory use the whole-sequence selection.

\paragraph{Cost.}
\label{sec:complexity}
Dense attention costs $\mathcal{O}(L^2d)$. DSALT computes the scores in one $\mathcal{O}(Ld)$ pass, selects the top-$k$ in $\mathcal{O}(L\log k)$, and attends over $w(i)+k$ positions per token, for $\mathcal{O}(L(\bar w+k)d)$ in total. At the $4096$-token training length each query attends to about $4\%$ of the context, and at $131{,}072$ tokens to about $0.1\%$. A custom Triton kernel works directly on the window-plus-landmark support, so the saving is real in wall-clock time rather than emulated by masking. The block-causal selection repeats the top-$k$ for every block of $512$ queries, about $L^2/512$ comparisons per head. It is not in the kernel, so the latencies we report use the whole-sequence selection. Table~\ref{tab:complexity} in Appendix~\ref{app:complexity-table} compares the costs of all four mechanisms.

\section{What the Restricted Support Changes}
\label{sec:contraction}
\label{sec:background}
\label{sec:theory}
\label{sec:decoupling}
\label{sec:quarantine}
\label{sec:landmarks-coupling}
Restricting the support also changes how strongly a layer pulls tokens together. This section explains why DSALT restricts the support and gives a measure of the operator, the Dobrushin coefficient. It does not predict perplexity: Section~\ref{sec:results-mechanism} shows that operators with similar coefficients extrapolate very differently.

\paragraph{Row overlap and the Dobrushin coefficient.}
Take two tokens $i\le j$. Both average over the positions $1,\dots,i$. The more weight their rows put on the same positions, the more their outputs are made of the same ingredients and the closer they end up. The relevant quantity is the overlap of the rows, $\sum_m\min(P_{im},P_{jm})$. The Dobrushin coefficient~\citep{dobrushin1956central} of $P$ is one minus the smallest such overlap,
\begin{equation}
    \label{eq:dobrushin-def}
    \rho(P) \;=\; 1 - \min_{i,j} \sum_{m=1}^{\min(i,j)} \min\!\left(P_{im},\, P_{jm}\right).
\end{equation}
It bounds how much one layer can shrink the gap between two outputs, $\|P_iV-P_jV\|\le\rho(P)\,\max_{m,m'}\|V_m-V_{m'}\|$. If $\rho<1$, the layer is a contraction. A value near $1$ means that some rows are close to disjoint and the layer barely contracts in the worst case. Because $\rho$ is set by the least-overlapping pair, it holds for every pair, and for a sparse pattern a single pair of rows with disjoint supports already gives $\rho=1$.

\paragraph{Dense attention always contracts.}
A softmax never returns an exact zero, and bounded logits keep every row overlap away from zero.

\begin{proposition}[Dense attention is a strict contraction]
\label{prop:noise_accelerates}
Assume $|q_i^\top k_m|/\sqrt{d_k}\le B$ for all $i,m$. Then for every layer and every pair of positions $i\le j$,
\begin{equation}
    \label{eq:pair_floor}
    \sum_{m\le i} \min\!\bigl(P_{im},P_{jm}\bigr) \;\ge\; e^{-2B}\,\frac{i}{j},
    \qquad\text{so}\qquad
    \rho(P) \;\le\; 1 - e^{-2B}\,\min_{i\le j}\frac{i}{j} \;<\; 1 .
\end{equation}
The floor holds for any inputs with bounded logits, perturbed or not, and the row overlap changes at most linearly with a perturbation of the queries, with a constant set by the query and key norms (Appendix~\ref{app:proof-noise-accelerates}).
\end{proposition}

\noindent The proof uses only that each softmax entry is at least $e^{-2B}/i$ (Appendix~\ref{app:proof-noise-accelerates}). The bound is weak for long sequences, since the worst pair has $i/j\approx1/L$ and the bound only guarantees $\rho\le1-e^{-2B}/L$. It establishes that every dense layer contracts, and the values of $\rho$ we report are measured, not taken from the bound. The Dobrushin coefficient is submultiplicative, so composing $D$ layers multiplies the factors. If only the attention matrices are composed, applied to fixed values $V$ with $\|V_m\|\le\nu$, any two rows of $h^{(D)}=P^{(D)}\cdots P^{(1)}V$ satisfy
\begin{equation}
    \label{eq:coupling-bound}
    \left\|h_i^{(D)} - h_j^{(D)}\right\|_2 \;\le\; 2\nu \prod_{l=1}^{D} \rho\bigl(P^{(l)}\bigr),
\end{equation}
and the right side goes to zero with depth whenever the factors stay below $1$. Without the residual stream, this is the rank collapse proved by \citet{dong2021attention}. With value projections, normalization and feed-forward layers in between, the bound picks up their Lipschitz constants, and we use it only to explain why overlapping rows contract.

\paragraph{What the residual stream changes.}
Trained Transformers add the input back after every attention layer, and this identity path opposes the contraction. The bound~\eqref{eq:coupling-bound} is therefore a statement about the attention operator, not a prediction that hidden states collapse. For this reason we measure $\rho$ on the attention matrices, and Section~\ref{sec:results-operator} checks the hidden states separately.

\paragraph{Distant rows overlap only on the landmarks.}
Under DSALT, two tokens whose windows are disjoint share only the landmark positions, so the overlap of their rows is at most the mass they put on landmarks. If the weights on the support $s=w+k$ are close to uniform, this mass is about $k/s$. The cosine similarity of the two rows is then at most about $k/(w+k)$, up to a factor $((1+\varepsilon)/(1-\varepsilon))^2$ when every weight is within a factor $1\pm\varepsilon$ of uniform (Appendix~\ref{app:coupling-bounds}). With $k=32$ and $w$ between $64$ and $256$, the setting of the from-scratch models, $k/(w+k)$ lies between $0.11$ and $0.33$. The cap comes from the support, not from training, and it describes the near-uniform case; trained DSALT weights are more selective (Section~\ref{sec:results-secondary}). Under the same condition each row puts only about $k/s$ of its mass on landmarks, so distant information flows slowly but is not cut off (Appendix~\ref{app:quarantine}).

\paragraph{What this does and does not imply.}
The collapse argument of \citet{dong2021attention} assumes that every row of $P$ covers the whole prefix. Under DSALT it does not, so their bound does not transfer. We do not prove that DSALT avoids collapse: neighbouring windows overlap, the shared landmarks couple all rows, and the residual stream is outside the analysis. The bound~\eqref{eq:coupling-bound} depends on the row overlap and not on the second singular value $\sigma_2(P)$, so changing the support need not move $\sigma_2$. In our models $\sigma_2$ does not separate the operators consistently (Section~\ref{sec:results-secondary}).

\section{Experiments}
\label{sec:experiments}
\label{sec:results}
We ask three questions. What does DSALT cost at the training length, and what does it gain beyond it? Does it still depend on the distant context, unlike a sliding window? And how strongly does each of its layers contract compared with dense attention?

\subsection{Setup}
\label{sec:setup}
\paragraph{Models.}
We train three model families from scratch: $70$M parameters with $14$ layers, width $512$ and $8$ heads; $0.3$B with $18$ layers, width $1024$ and $16$ heads; and $170$M with $48$ layers, width $512$ and $8$ heads, chosen deep because contraction compounds with depth. Within a family the dense and DSALT models are identical (RMSNorm, SwiGLU, rotary embeddings, initialization, data, optimizer). They differ only in the attention operator, which adds $d+H+1$ parameters per layer for the window map and the $\alpha$ weights. DSALT uses windows between $N_{\min}=64$ and $N_{\max}=256$ tokens and $k=32$ landmarks in all three. Each training step processes $256$ sequences of $4096$ tokens, about one million tokens. The $70$M and $48$-layer models train for $5$k steps (about $5$B tokens), and the $0.3$B models for $15$k steps (about $16$B tokens, $2.3$ passes over the training data). At $48$ layers we also train two sparse controls with a matched budget, a sliding window (SWA) and a fixed-stride sparse Transformer (Sparse-T) in the style of \citet{child2019sparse}.

\paragraph{Data and training.}
The from-scratch models are trained at context $4096$ on a mix of PG19 books~\citep{rae2020compressive}, arXiv papers~\citep{cohan2018discourse} and FineWeb-Edu pages~\citep{penedo2024fineweb}. Training windows are cut within documents, so only documents longer than a window contribute. These windows hold about $6.8$B tokens, and about $56\%$, $15\%$ and $29\%$ of them come from the three sources (approximate, since some shards mix sources; one shard, about $7\%$ of the windows, duplicates another). All models are trained with AdamW and a cosine schedule, on a single A100 in \texttt{bfloat16}. The from-scratch models use the GPT-2 tokenizer and a learning rate of $2\times10^{-4}$, with $500$ warm-up steps ($800$ for the $0.3$B models). Depth, parameters and tokens change together across the three families, so we read agreement across them as robustness, not as a scaling trend. The $70$M and $48$-layer families share width, heads, data and steps and differ only in depth.

\paragraph{Graft.}
To test a larger pretrained model, we replace the attention of Qwen2.5-3B ($36$ layers) with each of the four operators and fine-tune for $2000$ steps at context $4096$ on PG19 books. There DSALT uses windows between $32$ and $512$ tokens and $k=32$ landmarks, and the controls use a $312$-token window, the mean DSALT window on this model, and Sparse-T uses a stride of $128$, which gives $32$ global columns at $4096$ tokens, as many as DSALT's landmarks. The landmark selection of the graft is far less trained than in the from-scratch models, so we report it separately. Its perplexities use the Qwen tokenizer and are not comparable with the from-scratch ones.\footnote{Code, kernels, baselines, and raw results: \url{https://github.com/LeonardoCofone/dsalt}. The Triton kernels are also packaged as a standalone PyTorch library for training and inference: \url{https://github.com/LeonardoCofone/dsalt-library}.}

\paragraph{Measurements.}
\label{par:depth-mean}
For the long-context sweep we take $8$ windows of each length from the ends of the longest evaluation documents, the same windows for every model and partly the same documents across lengths. The evaluation documents come from the validation splits of PG19 and arXiv, disjoint from the training data, and the longest of them are PG19 books. We report the token-weighted perplexity over all tokens of the windows. Beyond $4096$ tokens all models use the same NTK-aware rotary scaling, which multiplies the rotary base by $(L/4096)^{d_k/(d_k-2)}$ for head dimension $d_k$, and the default softmax temperature. Latency is the median forward time of the whole model over $5$ runs after $2$ warm-up runs, with dense attention computed by PyTorch's scaled dot-product attention with the FlashAttention backend. \label{sec:erank}The effective rank of a matrix is $r_{\mathrm{eff}}=\exp(-\sum_i p_i\log p_i)$, with $p_i=\sigma_i/\sum_j\sigma_j$ its normalized singular values~\citep{roy2007effective}; it equals $1$ when all rows are the same vector and grows with the number of directions they span. The per-layer statistics ($\rho$, effective ranks of the attention matrices and of the hidden states, attention entropy and attention-sink score) use $20$ evaluation sequences of up to $4096$ tokens, and a model is summarized by the mean over its layers. $\rho$ is computed on the head-averaged attention matrix of each layer, over $256$ rows spaced evenly through the second half of the sequence. Over all rows $\rho$ would be close to $1$ for any causal attention, because the first row is a point mass on position $1$, so the restriction measures contraction among tokens with a long prefix. The head average is not the operator that multi-head attention applies, so $\rho$ is a descriptive probe of the attention pattern rather than an exact contraction factor. Both choices make $\rho$ lower than it would be per head over all rows, for dense and DSALT alike, so the values are best compared across operators. The sink score is the mean weight on the first position. Single layers can mislead: in the $48$-layer dense model the top layers barely contract (in each seed one of the last three layers reaches $\rho\ge0.98$) while the mean is $0.766$. The $48$-layer dense and DSALT models are trained with three seeds ($1$, $999$, $6767$), and we report mean $\pm$ standard deviation over seeds; all other models are single runs.

\subsection{Long Context and Speed}
\label{sec:results-longcontext}
\paragraph{At the training length.}
Within $4096$ tokens dense attention is slightly ahead at every from-scratch scale: $13.38$ against $13.73$ at $70$M ($2.6\%$), $8.07$ against $8.30$ at $0.3$B ($2.9\%$), and $11.30\pm0.10$ against $11.45\pm0.02$ at $48$ layers ($1.4\%$). At $48$ layers the gap has the same sign in all three seeds and is of the order of their spread, so it is consistent with a cost of attending to a small part of the context, about $4\%$ at this length. On the graft DSALT is slightly ahead already at $4096$ tokens ($6.88$ against $6.95$).

\begin{figure}[H]
    \centering
    \includegraphics[width=1.0\linewidth]{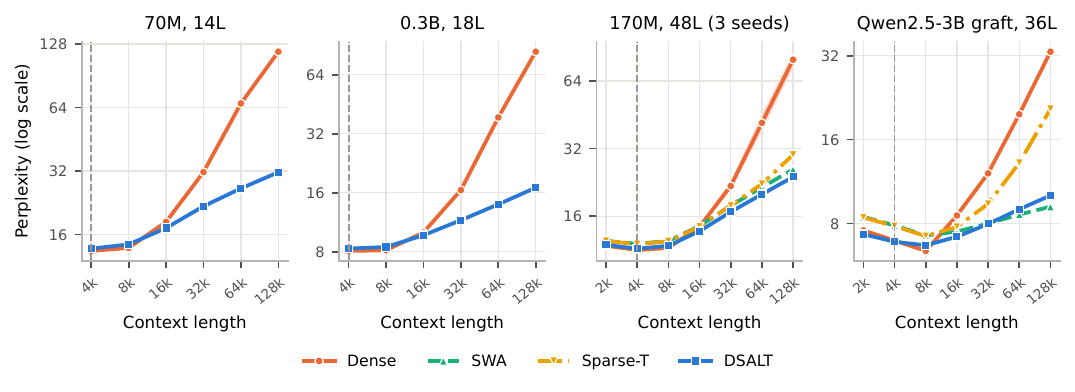}
    \caption{Perplexity against context length (both axes logarithmic). All models are trained at $4096$ tokens (dashed line). For the $48$-layer model, dense and DSALT lines are the mean over three seeds and shaded bands the range across seeds; the sparse controls and all other models are single runs. The $48$-layer DSALT curve uses the block-causal landmark selection (Section~\ref{sec:dsalt}), the other DSALT curves the whole-sequence selection. In the models trained from scratch DSALT is $1$ to $3\%$ behind dense within the training length and ahead from $16{,}384$ tokens on; on the graft it is $1\%$ ahead already at $4096$ tokens.}
    \label{fig:ppl_crossover}
\end{figure}

\paragraph{Beyond it.}
The order reverses at $16{,}384$ tokens in all three families ($13.71\pm0.02$ against $14.36\pm0.18$ at $48$ layers), and the gap then grows fast (Figure~\ref{fig:ppl_crossover}). On the $48$-layer models it is $5.1\pm1.0$ at $32{,}768$ tokens, $21.6\pm3.7$ at $65{,}536$ and $55.6\pm6.3$ at $131{,}072$, where DSALT reaches $23.9\pm0.6$ and dense $79.6\pm6.8$. Almost all the variation across seeds is in the dense model, whose perplexity at $131{,}072$ spans $13.7$ points against $1.0$ for DSALT. On the first seed, where all four operators were trained, DSALT ($24.3$) is ahead of SWA ($25.8$) and Sparse-T ($30.0$) at $131{,}072$ tokens. The margin over SWA is small, $1.5$ points ($1.9$ with the whole-sequence selection, which gives $23.9$ on this seed), and comes from a single run. We therefore rest the distinction from SWA on the counterfactual test of Section~\ref{sec:results-counterfactual}, not on this margin. On the graft, with the whole-sequence selection, DSALT reaches $10.1$ against $33.1$ for dense, while SWA reaches $9.2$. A window that never reads the distant context degrades almost as little as DSALT, so most of the long-context gap to dense attention is shared by restricted supports. Part of the gap may also come from extrapolation and temperature (Section~\ref{sec:results-counterfactual}).

\paragraph{Speed and memory.}
At the $4096$-token training length DSALT is slower than FlashAttention, by $1.1\times$ on the graft to $2.5\times$ at $48$ layers, because selection and the sparse kernel have a fixed cost. From $16{,}384$ tokens DSALT is both more accurate and faster. At that length it takes $47$ against $58$ ms at $70$M, $111$ against $146$ at $0.3$B, and $127$ against $166$ at $48$ layers. At $131{,}072$ tokens it is $7.3\times$ faster on the $48$-layer model ($752$ against $5510$ ms) and $3.6\times$ faster on the graft ($4840$ against $17{,}459$ ms), with $5.6\times$ at $70$M and $5.5\times$ at $0.3$B in between. The sliding window is faster still ($613$ ms at $48$ layers and $4413$ ms on the graft), so this speed belongs to restricted supports in general, not to DSALT over SWA. Our Sparse-T implementation is slower than FlashAttention at this length. Peak memory is the same as FlashAttention at every length we measured, and both grow linearly with $L$. The saving is against attention that materializes the full matrix, which needs $45$ GB at $16{,}384$ tokens on the $0.3$B model against $3.6$ GB for DSALT and runs out of memory at $32{,}768$ (Appendix~\ref{app:figures}, Figure~\ref{fig:latency}).

\subsection{Does DSALT Depend on the Distant Context?}
\label{sec:results-counterfactual}
\begin{figure}[H]
    \centering
    \includegraphics[width=0.9\linewidth]{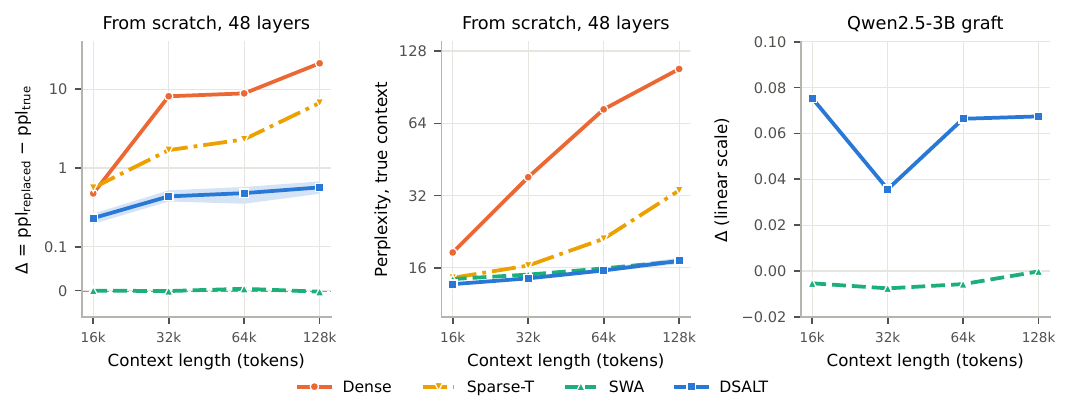}
    \caption{Counterfactual test. The distant context (everything before the last $4096$ tokens) is replaced with unrelated text, and only the final $512$ tokens are scored. Left: change in their perplexity, $\Delta>0$ when the predictions depend on the distant context (symmetric log scale, linear below $0.1$). Middle: their perplexity with the true context, which is not the perplexity of Figure~\ref{fig:ppl_crossover}. Right: $\Delta$ on the graft, on a linear scale, for DSALT and SWA only (Section~\ref{sec:results-counterfactual}). From scratch, DSALT is the mean over three seeds with the block-causal selection and the band is the range across seeds; the other operators are single runs. On the graft DSALT uses the whole-sequence selection. SWA stays at $\Delta\approx0$. DSALT has a small positive $\Delta$ while its perplexity stays low. Dense attention and Sparse-T are sensitive, but their perplexity grows sharply.}
    \label{fig:counterfactual}
\end{figure}

\paragraph{The test.}
A low long-context perplexity does not show that a model reads the distant context, since a sliding window never does. We keep the last $4096$ tokens unchanged and replace everything earlier with text from an unrelated document. We then score only the final $512$ tokens, which lie inside the kept part, so these perplexities differ from those of Section~\ref{sec:results-longcontext}, and record the change
\begin{equation}
    \Delta \;=\; \mathrm{ppl}_{\mathrm{replaced}} - \mathrm{ppl}_{\mathrm{true}} .
\end{equation}
A model whose predictions depend on the distant context is affected by the swap ($\Delta>0$), and a model that ignores it is not ($\Delta\approx0$). $\Delta$ does not rank models by quality. A positive $\Delta$ shows dependence, not benefit, since showing that the distant context helps would need a comparison with that context removed, which we did not run. DSALT is evaluated here with the block-causal selection. Its landmarks are still selected with statistics of the text before each block, so the swap also changes which tokens inside the kept region become landmarks. The test therefore shows that DSALT's predictions depend on the distant context, but it does not separate reading the distant text directly from this change in landmark selection. We run it on the $48$-layer models and on the graft, at lengths from $16{,}384$ to $131{,}072$ (Figure~\ref{fig:counterfactual}).

\paragraph{SWA ignores the distant context.}
SWA's $\Delta$ stays between $-0.003$ and $+0.004$ at every length, and within $\pm0.008$ on the graft. It never attends to the distant text directly. Stacked layers of windows could in principle carry part of it to the scored tokens, and $\Delta\approx0$ shows that the model does not use it. This also explains how SWA reaches perplexities close to DSALT's on the graft at long context without using the distant text.

\paragraph{DSALT depends on it and stays stable.}
DSALT's $\Delta$ is positive and small in all three seeds. On average it is $+0.23$, $+0.44$, $+0.48$ and $+0.57$ from $16{,}384$ to $131{,}072$ tokens, with single seeds between $+0.20$ and $+0.68$, on a true-context perplexity that rises only from $13.7$ to $17.1$. At the longest length the swap costs about $3\%$ of its perplexity ($2.8$ to $4.1\%$ across seeds). With the whole-sequence selection $\Delta$ lies between $+0.19$ and $+0.65$, so the dependence does not come from the non-causal selection. On the graft, with the whole-sequence selection, $\Delta$ stays between $+0.04$ and $+0.08$ on a perplexity of $8.3$ to $8.9$. SWA, scored on the same windows with the same procedure, moves by at most $0.004$ from scratch, so the swap alone does not produce a $\Delta$ in a model that cannot read the replaced text. Repeated evaluations vary more. An earlier run of the seed-1 model with the whole-sequence selection and the same windows gave $\Delta=+0.75$ at $131{,}072$ tokens instead of $+0.65$, and the two runs differ by $0.02$ to $0.10$ across lengths. This is smaller than DSALT's $\Delta$ at every length, and every DSALT $\Delta$ we measured is positive.

\paragraph{Dense and Sparse-T depend on it and break down.}
The dense model also depends on the distant context, but its true-context perplexity climbs from $18.5$ to $107.8$ and the swap adds up to $+21.3$. Sparse-T sits between the two, with $\Delta$ up to $+6.7$ and perplexity up to $33.6$ from scratch. The $\Delta$ values of different operators are not directly comparable, because the dense $\Delta$ sits on a perplexity that has already broken down. Relative to its own perplexity, the swap costs about $20\%$ for dense and $3\%$ for DSALT at $131{,}072$ tokens. Among the from-scratch models, DSALT is the only operator whose predictions depend on the distant context while both its perplexity and that dependence stay under control. On the graft, the dense and Sparse-T runs of this test give perplexities far above those of the same models in Section~\ref{sec:results-longcontext} (for dense, $96.8$ against $8.55$ at $16{,}384$ tokens), on a different evaluation corpus. We could not trace the difference, so we do not use these two runs.

\paragraph{Extrapolation and temperature.}
All models are trained at $4096$ tokens, so the long-context numbers mix the contraction of the dense operator with its failure to extrapolate rotary positions $32\times$ beyond training. Our data cannot separate the two, but two points hold. $\rho$ is measured at the training length with no scaling, so the dense contraction exists before any extrapolation. And DSALT's landmarks reach extrapolated positions that SWA never touches, so the difference between the two in this test does not come from DSALT avoiding scaled positions. A third cause is the softmax temperature. Evaluated beyond its training length at the default temperature, a dense baseline can be miscalibrated, which makes changes to attention look better than they are~\citep{navasardyan2026temperature}. We did not calibrate the temperature, so part of the gap to dense attention may come from this. Separating these causes requires models trained at long context.

\subsection{Contraction Layer by Layer}
\label{sec:results-mechanism}
\begin{figure}[H]
    \centering
    \includegraphics[width=0.72\linewidth]{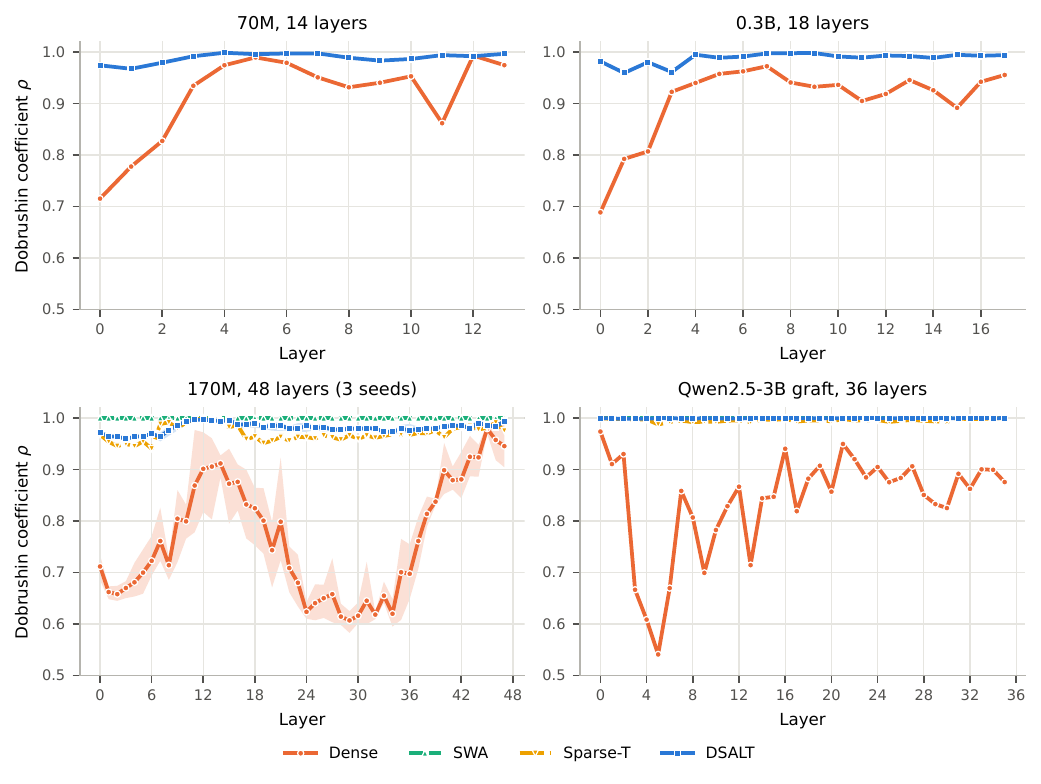}
    \caption{Dobrushin coefficient $\rho$ in every layer. Lower values mean a more contractive layer; the dashed line is $\rho=1$. For the $48$-layer model, lines are the mean over three seeds and shaded bands the range across seeds. Dense attention contracts in every model and most strongly in the deep ones. DSALT stays between $0.955$ and $1$. SWA sits at exactly $1$ because it never mixes distant tokens; Sparse-T lies just below DSALT.}
    \label{fig:dobrushin}
\end{figure}

Figure~\ref{fig:dobrushin} shows $\rho$ for every layer of every model.

\paragraph{Dense.}
The dense operator contracts in every model. Its mean over layers is $0.91$ at $70$M and at $0.3$B, with the lowest layers at $0.72$ and $0.69$. At $48$ layers it drops to $0.766\pm0.004$, with $34\pm1$ of the $48$ layers below $0.85$ and the lowest at $0.58$. The Qwen2.5-3B graft shows the same pattern, with a mean of $0.84$ and one layer at $0.54$. Only the top few layers of the deep models approach $1$.

\paragraph{DSALT.}
DSALT stays near $1$ everywhere. Its layer mean is $0.989$, $0.988$ and $0.981\pm0.001$ on the three from-scratch families and $0.9996$ on the graft, and its lowest value is $0.955$ over every from-scratch layer and seed ($0.998$ on the graft). The gap to dense grows with depth, from $+0.07$ and $+0.08$ at the two shallow families to $+0.215\pm0.004$ at $48$ layers.

\paragraph{The sparse controls.}
SWA has $\rho=1.0000$ at every layer, because tokens far apart have disjoint windows and their rows share nothing. Sparse-T sits just below DSALT, at $0.970$ on the $48$-layer model and $0.996$ on the graft. A coefficient near $1$ is expected for any sparse pattern in which distant tokens have disjoint windows, so the informative curve in Figure~\ref{fig:dobrushin} is the dense one. $\rho$ also does not predict long-context perplexity across operators. The $70$M and $0.3$B dense models have $\rho=0.91$, yet from $4096$ to $131{,}072$ tokens their perplexity grows $8.8$ and $10.4$ times, against $7.0$ times at $48$ layers. Sparse-T has a $\rho$ close to DSALT's yet reaches $30.0$ against $24.3$ at $131{,}072$ tokens (single run; Section~\ref{sec:results-longcontext}).

\subsection{The Operator Changes, the Hidden States Do Not}
\label{sec:results-operator}
\paragraph{Attention matrices.}
The effective rank of the attention matrix is higher for DSALT in all three from-scratch families: $+16\%$ at $70$M ($2296$ against $1982$), $+6\%$ at $0.3$B ($2282$ against $2162$), and $+20.8\pm3.5\%$ at $48$ layers ($1866\pm21$ against $1546\pm45$). Rows that overlap less can spread the attention mass over more independent patterns, in line with the higher $\rho$ of the sparse operators, although among them the rank does not follow $\rho$. It holds for the mean over layers, not layer by layer, since the last layer alone varies across seeds by more than the effect. It is also not specific to DSALT: on the first seed the two sparse controls reach $+28\%$ (SWA) and $+27\%$ (Sparse-T), against $+23\%$ for DSALT. On the graft the attention rank does not separate ($2168$ against $2284$ for dense).

\paragraph{Hidden states.}
The effective rank of the hidden states is the same for every operator. DSALT differs from dense by $+1.5\%$, $+1.0\%$ and $-0.8\pm0.5\%$ on the three families and by $-1.0\%$ on the graft, and the sparse controls sit in the same range. The residual stream, which the contraction bound leaves out, is the likely reason the representations stay diverse at these depths (Section~\ref{sec:contraction}). The long-context advantage is therefore not accompanied by more diverse hidden states.

\subsection{Other Statistics}
\label{sec:results-secondary}
Restricting the support also makes attention more selective. Averaged over layers, DSALT has lower attention entropy than dense on all three from-scratch families ($3.77$ against $5.26$, $3.60$ against $5.01$, and $4.16\pm0.02$ against $6.16\pm0.02$). It also has a lower attention-sink score ($0.0013$ against $0.0027$, $0.0033$ against $0.0188$, and $0.0020$ against $0.0036$). DSALT's entropy is also below that of a uniform distribution over its smallest support, $\ln 96\approx4.56$, so its weights concentrate within the support rather than spreading evenly over fewer positions. On the graft the sink score separates strongly ($0.022$ against $0.303$) but the entropy does not ($2.98$ against $3.09$). The sparse controls reach the same low values at $48$ layers (entropy $4.10$ for SWA and $4.18$ for Sparse-T, sink $0.0018$ and $0.0017$), so these are signatures of a restricted support, not of DSALT alone. This agrees with recent theory showing that dense attention smooths representations more than sparse attention under conditions often met in practice~\citep{sukenik2026sink}. The second singular value of the attention matrix, the spread of head specialization and the mean distance between tokens show no consistent difference between the operators. Per-layer profiles are in Appendix~\ref{app:figures} (Figures~\ref{fig:eff_rank} and~\ref{fig:attn_entropy_sink}).

\section{Related Work}
\label{sec:related}
\paragraph{Rank collapse and oversmoothing.}
\citet{dong2021attention} proved that pure self-attention loses rank doubly exponentially with depth, and \citet{noci2022signal} showed how rank collapse at initialization hinders training and how scaling the residual branches prevents it. \citet{geshkovski2023mathematical} proved that tokens cluster in a mean-field depth limit, and \citet{wu2024masks} proved that sparse or local attention masks slow down the rank collapse of masked attention, the closest theoretical precedent for restricting the support. Changing the normalizer does not remove the problem: doubly stochastic attention with Sinkhorn normalization preserves rank better than softmax in practice, but still collapses doubly exponentially without skip connections~\citep{lapenna2026sinkhorn}. ASEntmax~\citep{vasylenko2025longcontext} targets the same long-context failure by replacing the softmax while keeping quadratic score computation, and could be combined with DSALT. \citet{sukenik2026sink} analyze sinks and diagonal patterns as ways for attention to avoid oversmoothing, and \citet{naitsaada2024mind} show that softmax attention also loses rank as the context grows, through a spectral gap of the attention matrix. Dobrushin coefficients have been computed for attention rollout in trained Transformers: contraction strengthens with depth in tabular models~\citep{biccari2026interior}, and \citet{rola2026equality} characterizes when the layerwise rollout bound is tight in vision and masked language models. Our contribution on this side is a per-layer measurement of the attention matrix itself in causal language models that differ only in the attention operator, and an operator that changes the support instead of the normalizer.

\paragraph{Sparse and efficient attention.}
Longformer~\citep{beltagy2020longformer}, BigBird~\citep{zaheer2020bigbird}, and the Sparse Transformer~\citep{child2019sparse} use fixed sparse patterns, Adaptive Attention Span learns how far back each head looks~\citep{sukhbaatar2019adaptive}, and state-space models such as Mamba~\citep{gu2023mamba} replace attention altogether, mainly for efficiency. The closest mechanism to DSALT is Landmark Attention~\citep{mohtashami2023landmark}, whose landmarks are extra trainable tokens that summarize fixed blocks and are retrieved through a gate. DSALT instead selects among the existing tokens by a content score. Other sparse designs also choose keys by content: the Routing Transformer clusters queries and keys with online $k$-means~\citep{roy2021routing}, Reformer groups them with locality-sensitive hashing~\citep{kitaev2020reformer}, and recent trainable designs select blocks or individual keys for each query, NSA combining compressed tokens, selected tokens, and a sliding window~\citep{yuan2025nsa}, MoBA routing each query to a few blocks in the manner of a mixture of experts~\citep{lu2025moba}, and DeepSeek Sparse Attention scoring the preceding tokens of each query with a lightweight indexer and keeping the top $k$~\citep{deepseek2025v32}; SparseK scores the key-value pairs with a learned network and keeps a fixed number for each query through a differentiable top-$k$ mask~\citep{lou2024sparsek}, and Gated Sparse Attention adds gates and lets the number of attended tokens vary with local uncertainty~\citep{shen2026gsa}. MoSA also selects individual tokens, $k$ per head, by expert-choice routing over the sequence~\citep{piekos2025mosa}. Its authors note that a top-$k$ over tokens is not autoregressive, as in all expert-choice routing and in the clustering of the Routing Transformer; Mixture-of-Depths makes such routing causal at sampling time with an auxiliary predictor~\citep{raposo2024mod}. DSALT has the same property: unlike DeepSeek Sparse Attention, which selects per query among preceding tokens, it selects its landmarks once per sequence and head from value and hidden-state norms, which is why we also evaluate it with a block-causal selection (Section~\ref{sec:dsalt}). At inference, StreamingLLM keeps the first tokens as attention sinks plus a recent window~\citep{xiao2024streamingllm}, and H2O keeps recent tokens plus the heavy hitters that receive the most attention~\citep{zhang2023h2o}. DSALT differs in scoring individual tokens by their value and hidden-state norms, the second factor of an attention output besides its weight~\citep{kobayashi2020attention}, rather than by query-key similarity or accumulated attention, and our focus is the contraction of the operator rather than efficiency alone. We did not compare against Landmark Attention at equal budget, so our experiments do not show that the content score matters beyond having landmarks at all.

\paragraph{Long context.}
Middle-of-context positions are known to be used poorly~\citep{liu2023lost}, and with bounded scores softmax attention gives a vanishing share of its mass to any fixed-length window of recent tokens as the context grows~\citep{lian2026causalot}. Training-free extrapolation methods rescale rotary positions~\citep{peng2024yarn} or combine a window with a few initial tokens~\citep{han2024lminfinite,xiao2024streamingllm}, and interleaving sliding-window layers with layers without positional encoding extrapolates far beyond the training length~\citep{puvvada2025swan}, in line with the strong long-context perplexity of our sliding-window control; we use NTK-aware scaling for all models and do not compare against these methods. Our long-context results are perplexity and the counterfactual test; we do not evaluate retrieval tasks.

\section{Limitations and Conclusion}
\label{sec:limitations}
\label{sec:conclusion}
\paragraph{Limitations.}
Only the $48$-layer dense and DSALT models have three seeds; the other families, the two sparse controls, and the graft are single runs, and the seeds share code and kernels. The three families do not form a scaling series (only the $70$M and $48$-layer families differ in depth alone), so we report no scaling law, and training is short: about $5$B tokens for the $70$M and $48$-layer families, about $16$B tokens for the $0.3$B family (repeating the data $2.3$ times), and $2000$ fine-tuning steps for the graft. The long-context results extrapolate $32\times$ beyond the training length, so absolute perplexities are high and we report the relative order. The gap to dense attention mixes contraction with the extrapolation failure of dense attention and with an uncalibrated temperature (Section~\ref{sec:results-counterfactual}), and most of it is shared by any restricted support. $\rho$ is a descriptive probe whose link to long-context behaviour our data do not establish: the $70$M and $0.3$B dense models have $\rho=0.91$ yet degrade as much as or more than the $48$-layer one, and Sparse-T has $\rho=0.970$, close to DSALT, yet degrades more ($30.0$ against $24.3$ at $131{,}072$ tokens, single run). Whether the order holds for models trained at long context is the main open question. We do not test retrieval of specific facts from the distant context: the counterfactual shows that DSALT depends on that context, not that it benefits from it or how precisely it uses it. The counterfactual does not separate reading the distant text from the change in landmark selection that the swap causes, and on the graft we could not use its dense and Sparse-T runs. We do not compare against Landmark Attention, a window with sink tokens, or tuned long-context systems at equal budget, and we have no ablation of the adaptive window or of the landmark score, so the paper does not show that either ingredient matters on its own. The support bounds of Section~\ref{sec:theory} assume near-uniform weights on the support, while the lower attention entropy of Section~\ref{sec:results-secondary} shows that trained DSALT weights are selective, so they describe an idealized case, and we give no theorem on collapse for DSALT. The hidden-state rank is the same for all operators at the depths we train. $\rho$ is measured on head-averaged attention, which can make rows look more alike than in any single head, and we did not measure which positions carry the row overlap of the dense models; the mean weight on the first position is only $0.4\%$ in the $48$-layer dense model, so the first token alone does not explain it, but other frequently attended positions may. The block-causal evaluation covers the $48$-layer models only: the other DSALT numbers, $\rho$, and the per-layer statistics use the whole-sequence selection, whose effect we measured at $48$ layers ($2.3\%$ at most), and the block-causal selection is not in the kernel, so its latency is not measured. The models were trained with the whole-sequence selection, with statistics computed over packed micro-batches (Appendix~\ref{app:dsalt-details}); training with the block-causal one is untested.

\paragraph{Conclusion.}
DSALT gives each token an adaptive local window and a few distant landmarks chosen by content, and a custom kernel computes attention only on this support. Trained from scratch at $4096$ tokens, it costs $1$ to $3\%$ in perplexity at the training length. At $131{,}072$ tokens it reaches $23.9$ perplexity against $79.6$ for dense attention on our deepest model and, with the whole-sequence selection of the kernel, runs $3.6$ to $7.3\times$ faster than FlashAttention. Much of this gain is shared by restricted supports, since a sliding window degrades almost as little. Among the operators trained from scratch, DSALT is the only one that depends on the distant context by a small amount while keeping a low long-context perplexity. Measured layer by layer, dense attention contracts in every model we trained, most strongly in the deepest, while DSALT stays close to $\rho=1$, although this property alone does not predict long-context perplexity. The $48$-layer perplexities use a landmark selection that sees only earlier tokens, and selecting over the whole sequence changes them by at most $2.3\%$. Whether the order holds for models trained at long context and evaluated at a calibrated temperature is the main open question.

\section*{Acknowledgments}
Computational resources were provided by the Institute for High Performance Computing and Networking of the National Research Council of Italy (ICAR-CNR).

\section*{AI Use Statement}
Large language models were used as assistive tools for coding, analysis, literature search and editing. Every number is computed from the raw results released in the public repository. The author checked all AI-assisted work and takes full responsibility for the content.

\bibliographystyle{tmlr}
\bibliography{main}

\appendix

\section{DSALT Construction Details}
\label{app:dsalt-details}

\paragraph{Adaptive window.}
Each attention layer predicts the window of token $i$ from the input of the layer, $w(i)=N_{\min}+\lfloor\sigma(f(x_i^{(l-1)}))(N_{\max}-N_{\min})\rfloor$, with $f$ a learned linear map. During training the window has a hard core and a soft edge: the last $4$ keys at the boundary are weighted by $\sigma((\tilde w(i)-d)/\tau_{\mathrm{win}})$ with $\tau_{\mathrm{win}}=1$, where $d$ is the distance from the query and $\tilde w(i)$ the window before the floor, so that gradients reach $f$.

\paragraph{Landmark selection.}
For every head, each token receives the hybrid score of Section~\ref{sec:landmarks}, with both norms standardized over all positions of the sequence. During training the statistics are computed over the packed micro-batch ($16$ sequences in the released configuration) rather than per sequence; every evaluation processes one sequence at a time. Under grouped-query attention the value norm is computed per key-value group. Tokens whose position is smaller than their own window size are excluded, and the top-$k$ scores of each head and sequence form the landmark set, whose keys and values are gathered once. The selection itself is not differentiable; during training each selected landmark's logit is biased by $\log\sigma(s_j(\alpha)/\tau_{\mathrm{lmk}})$ with $\tau_{\mathrm{lmk}}=2$, so that gradients reach $\alpha^{(l,h)}$; at inference the bias is zero. For the block-causal evaluation the queries are split into blocks of $512$, the landmarks of a block are the top-$k$ among the positions before it, with both norms standardized over that prefix using cumulative statistics, and the window is unchanged; this path is implemented in PyTorch and reproduces the kernel within $0.2\%$ in perplexity when the selection is over the whole sequence.

\paragraph{Kernel.}
At inference a Triton kernel processes blocks of queries. For each block it loads only the key blocks that cover the windows of its queries, applies the per-query window bounds $[\,i-w(i)+1,\,i\,]$, then adds the $k$ landmark keys at positions $p$ with $p\le i$ and $p<i-w(i)+1$, accumulating with an online softmax as in FlashAttention. No $L\times L$ mask is formed.

\paragraph{Imperfect correlation of the two ranking signals.}
The two norms are not redundant. Since $\mathbb{E}[\|x_j W^V\|_2^2] = \mathrm{tr}(\Sigma_x W^V (W^V)^\top)$ with $\Sigma_x=\mathbb{E}[x_j^\top x_j]$, how closely the two scores track depends on the alignment of the principal directions of $\Sigma_x$ and $W^V(W^V)^\top$: when $W^V$ is isotropic the scores are proportional and $\alpha^{(l,h)}$ is irrelevant, but when $W^V$ is anisotropic the rankings diverge and combining them surfaces candidates that either alone would rank low. Because anisotropy varies across layers and heads, the balance is learned per head.

\paragraph{Initialization and cost.}
The $\tilde{\alpha}^{(l,h)}$ are one scalar per head and layer, initialized to $\sigma^{-1}(0.6)\approx 0.405$ so that $\alpha^{(l,h)}=0.6$ at the start of training. The score is one $\mathcal{O}(Ld)$ pass per head, the top-$k$ selection is $\mathcal{O}(L\log k)$, and each query attends to $w(i)+k$ positions, giving $\mathcal{O}(L(\bar w+k)d)$ overall.

\section{Complexity and Connectivity Comparison}
\label{app:complexity-table}

\begin{table}[H]
    \centering
    \caption{Complexity and connectivity of attention mechanisms. DSALT has near-linear time and memory, direct access to distant tokens, an adaptive window, and $\rho$ close to $1$ (Section~\ref{sec:theory}). Here $w$ is the window ($\bar w$ its average for DSALT), $k$ the landmark count, $s_{\mathrm{str}}$ the stride of the summary columns of the Sparse Transformer~\citep{child2019sparse}, and $L$ the sequence length; $\bar w+k \ll L$. Memory counts the attention scores held at once.}
    \label{tab:complexity}
    \small
    \renewcommand{\arraystretch}{1.25}
    \begin{tabular}{lccccc}
        \toprule
        \rowcolor{headrow}
        \textcolor{white}{\textbf{Mechanism}} &
        \textcolor{white}{\textbf{Time}} &
        \textcolor{white}{\textbf{Memory}} &
        \textcolor{white}{\textbf{Global}} &
        \textcolor{white}{\textbf{Adaptive}} &
        \textcolor{white}{\textbf{Weak}} \\
        \rowcolor{headrow}
        \textcolor{white}{} &
        \textcolor{white}{} &
        \textcolor{white}{} &
        \textcolor{white}{\textbf{context}} &
        \textcolor{white}{\textbf{window}} &
        \textcolor{white}{\textbf{contraction}} \\
        \midrule
        Dense                    & $\mathcal{O}(L^2 d)$        & $\mathcal{O}(L^2)^\ddagger$ & \yes & \no  & \no  \\
        Sliding window (SWA)     & $\mathcal{O}(Lwd)$          & $\mathcal{O}(Lw)$       & \no  & \no  & \no$^\dagger$ \\
        Sparse Transformer       & $\mathcal{O}(L(w{+}L/s_{\mathrm{str}})d)$ & $\mathcal{O}(L(w{+}L/s_{\mathrm{str}}))$ & \yes & \no  & \yes \\
        \rowcolor{dsaltrow}
        \textbf{DSALT}           & $\boldsymbol{\mathcal{O}(L(\bar w{+}k)d)}$ & $\boldsymbol{\mathcal{O}(L(\bar w{+}k))}$ & \yes & \yes & \yes \\
        \bottomrule
    \end{tabular}

    {\small $^\dagger$ Measured $\rho=1$ (Section~\ref{sec:results-mechanism}); SWA reaches it only degenerately, by leaving distant tokens unmixed, while DSALT stays close to $1$ and keeps global connectivity. $^\ddagger$ With the scores materialized; FlashAttention never stores them and needs $\mathcal{O}(Ld)$ memory, which is why its memory grows linearly in Section~\ref{sec:results-longcontext}.}
\end{table}

\section{Deferred Proofs}
\label{app:proofs}

This appendix collects the proofs deferred from the main text.

\paragraph{Motivation: irrelevant tokens.}
\label{sec:noise-def}
The strict positivity of the softmax (Proposition~\ref{prop:noise_accelerates}) also lets irrelevant tokens into every output. If $\mathcal{N}(i)$ is the set of irrelevant positions for token $i$, their share of the output is $\eta_i=\sum_{j\in\mathcal{N}(i)}P_{ij}V_j$, and if irrelevant tokens are a fixed fraction of the context, the floor of Proposition~\ref{prop:noise_accelerates} keeps their total weight away from zero as the context grows. Once this share enters the next layer it shifts that layer's attention weights too, so contributions from different layers interact rather than add up (Lemma~\ref{lem:multiplicative}, Appendix~\ref{app:proof-multiplicative}). Which tokens are irrelevant cannot be read from a model, so $\eta_i$ is only a motivation, and we measure $\rho$ instead.

\subsection{Lemma~\ref{lem:multiplicative} (Cross-Layer Contamination) and its proof}
\label{app:proof-multiplicative}

\begin{lemma}[Cross-Layer Contamination]
\label{lem:multiplicative}
Assume bounded logits, and let $\mathcal{E}_i^{(t)}$ be the contamination injected into token $i$ by layer $t$ (all heads, after the output projection, with $\|W^O\|_2\le\beta$ and $\|V_j\|_2\le\nu$, and $P^{*}_{ij}=\max_h P^{(h,t)}_{ij}$), write $x_i^{(t-1)} = x_i^{(0)} + \delta_i^{(t-1)}$ with $\delta_i^{(t-1)} = \sum_{s=1}^{t-1}\mathcal{E}_i^{(s)}$, and let $G^{(t)}$ be the per-layer amplification envelope defined in~\eqref{eq:envelope}. Then
\begin{equation}
    \label{eq:multiplicative_bound}
    \bigl\|\mathcal{E}_i^{(t)}\bigr\|_2
    \;\leq\;
    \underbrace{\beta\nu H\textstyle\sum_{j\in\mathcal{N}(i)}P^{*}_{ij}}_{\text{zeroth order}}
    \;+\;
    \underbrace{\beta\nu H\, G^{(t)} \sum_{s=1}^{t-1} \bigl\|\mathcal{E}_i^{(s)}\bigr\|_2}_{\text{first order}}
    \;+\;
    O\!\left(\frac{\|\delta_i^{(t-1)}\|_2^2}{d_k}\right).
\end{equation}
The first-order term couples the current contamination to all preceding ones through the common coefficient $G^{(t)}$, so contributions from different layers interact rather than adding up independently. The bound is a recursion, not a closed form, and it tracks only the shift of token $i$'s own query; the perturbation of the keys and values of other tokens adds terms that it leaves out. It motivates the measurement and is not used in the experiments.
\end{lemma}

Recall the layerwise contamination operator $\mathcal{E}_i^{(t)} = W^O \operatorname{concat}(\eta_i^{(1,t)},\ldots,\eta_i^{(H,t)})$ with $\eta_i^{(h,t)} = \sum_{j\in\mathcal{N}(i)}P_{ij}^{(h,t)}V_j^{(t)}$, and the per-layer amplification envelope
\begin{equation}
    \label{eq:envelope}
    G^{(t)} \;\triangleq\; \max_{h\in[H]} \; \frac{\|W_Q^{(t)}\|_2}{\sqrt{d_k}}
    \max_{j\in\mathcal{N}(i)} \bigl\| k_j^{(t)} - \bar{k}_i^{(h,t)} \bigr\|_2,
    \qquad
    \bar{k}_i^{(h,t)} = \sum_{l=1}^{i} P_{il}^{(h,t)} k_l^{(t)} .
\end{equation}
The attention weight $P_{ij}^{(h,t)}$ depends on $x_i^{(t-1)}$ through the query $q_i^{(t)} = x_i^{(t-1)} W_Q^{(t)}$. Taylor-expanding $P_{ij}^{(h,t)}$ around $x_i^{(0)}$,
\begin{equation}
    P_{ij}^{(h,t)}\bigl(x_i^{(t-1)}\bigr)
    = P_{ij}^{(h,t)}\bigl(x_i^{(0)}\bigr)
    + \Bigl(\nabla_{x_i} P_{ij}^{(h,t)}\Bigr)^{\!\top} \delta_i^{(t-1)}
    + O\!\left(\|\delta_i^{(t-1)}\|_2^2\right),
\end{equation}
where the softmax--query Jacobian is the standard centered form
\begin{equation}
    \label{eq:softmax_jac}
    \nabla_{x_i} P_{ij}^{(h,t)}
    = \frac{P_{ij}^{(h,t)}}{\sqrt{d_k}}\, W_Q^{(t)}\Bigl( k_j^{(t)} - \bar{k}_i^{(h,t)} \Bigr) \;\in\; \mathbb{R}^{d},
    \qquad
    \bar{k}_i^{(h,t)} = \sum_{l=1}^{i} P_{il}^{(h,t)} k_l^{(t)}.
\end{equation}
Substituting into $\eta_i^{(h,t)} = \sum_{j\in\mathcal{N}(i)} P_{ij}^{(h,t)} V_j^{(t)}$, the first-order variation induced by $\delta_i^{(t-1)}$ is
\begin{equation}
    \Delta\eta_i^{(h,t)}
    = \sum_{j\in\mathcal{N}(i)} \Bigl(\bigl(\nabla_{x_i} P_{ij}^{(h,t)}\bigr)^{\!\top}\delta_i^{(t-1)}\Bigr) V_j^{(t)}.
\end{equation}
Taking norms, using $\|V_j^{(t)}\|_2 \leq \nu$ and Cauchy--Schwarz,
\begin{equation}
    \bigl\|\Delta\eta_i^{(h,t)}\bigr\|_2
    \;\leq\; \nu \sum_{j\in\mathcal{N}(i)} \bigl\|\nabla_{x_i} P_{ij}^{(h,t)}\bigr\|_2 \,\bigl\|\delta_i^{(t-1)}\bigr\|_2
    \;\leq\; \nu\, G^{(t)} \Bigl(\textstyle\sum_{j\in\mathcal{N}(i)} P_{ij}^{(h,t)}\Bigr) \bigl\|\delta_i^{(t-1)}\bigr\|_2,
\end{equation}
where the second inequality bounds $\|\nabla_{x_i} P_{ij}^{(h,t)}\|_2 \leq P_{ij}^{(h,t)} \|W_Q^{(t)}\|_2 \|k_j^{(t)}-\bar{k}_i^{(h,t)}\|_2/\sqrt{d_k} \leq P_{ij}^{(h,t)} G^{(t)}$ by the definition of $G^{(t)}$ in~\eqref{eq:envelope}. Since $\sum_{j\in\mathcal{N}(i)} P_{ij}^{(h,t)} \leq 1$, each head contributes at most $\nu\, G^{(t)} \|\delta_i^{(t-1)}\|_2$. Concatenating the $H$ heads and applying $\|W^O\|_2 \leq \beta$ gives the first-order term $\beta\nu H\, G^{(t)} \|\delta_i^{(t-1)}\|_2$, and $\|\delta_i^{(t-1)}\|_2 \leq \sum_{s=1}^{t-1}\|\mathcal{E}_i^{(s)}\|_2$ yields the stated sum. The zeroth-order term is the irrelevant share $\eta_i$ defined at the start of this appendix, evaluated at $x^{(0)}$: it is the irreducible per-layer injection of contamination, present even when $\delta_i^{(t-1)}=0$, and it carries no dependence on past layers. The compounding across depth is carried entirely by the first-order term, through the coefficient $G^{(t)}$. The remainder collects the second-order Taylor terms, which involve the softmax Hessian $\nabla^2_{x_i} P_{ij}^{(h,t)}$; each Hessian entry carries two factors of $1/\sqrt{d_k}$ and is therefore $O(1/d_k)$, so the remainder is $O(\|\delta_i^{(t-1)}\|_2^2/d_k)$. The constant in this $O(\cdot)$ grows with $\|W_Q\|_2^2$ and the squared key spread, so the first-order term dominates the remainder whenever $G^{(t)}\|\delta_i^{(t-1)}\|_2\ll1$, which reduces to $\|\delta_i^{(t-1)}\|_2\ll\sqrt{d_k}$ when $\|W_Q\|_2$ and the key spread are of order one, satisfied in the early-to-mid regime and for moderate depth; beyond it all second-order terms enter with non-negative sign under the absolute value, and the bound is no longer justified. The lemma is therefore a statement about the small-perturbation regime. \qed

\subsection{Proof of Proposition~\ref{prop:noise_accelerates} (Dense Attention Is a Strict Contraction)}
\label{app:proof-noise-accelerates}

\emph{(a) Per-pair contraction.}
Under $|q_i^\top k_m/\sqrt{d_k}|\le B$, each causal entry of row $i$ has numerator $e^{z_{im}}\ge e^{-B}$ (since $z_{im}\ge -B$) and denominator $\sum_{m'\le i} e^{z_{im'}}\le i\,e^{B}$ (a sum of $i$ terms each at most $e^{B}$), so
\[
    P^{(l)}_{im} \;=\; \frac{e^{z_{im}}}{\sum_{m'\le i} e^{z_{im'}}} \;\ge\; \frac{e^{-2B}}{i}
    \qquad\text{for every } m\le i,
\]
for any bounded-logit configuration, clean or perturbed. For a row pair $(i,j)$ with $i\le j$, the shared causal support is $\{1,\dots,i\}$, and using the floor on row $j$ (whose denominator is at most $j\,e^{B}$) gives $\sum_{m\le i}\min(P_{im},P_{jm})\ge \sum_{m\le i} e^{-2B}/j = e^{-2B}\,i/j$, which is~\eqref{eq:pair_floor}.

\emph{(b) Lipschitz stability.} We show that, with $g^{(l+1)}=1-\rho^{(l+1)}$ and $Z^{(0)}$ the unperturbed logit matrix,
\begin{equation}
    \label{eq:rho_decay}
    \bigl|\,g^{(l+1)} - g\bigl(\sigma(Z^{(0)})\bigr)\,\bigr| \;\le\; \gamma\,\bigl\|\delta^{(l)}\bigr\|_2 .
\end{equation}
The map $P \mapsto g(P)$ is $1$-Lipschitz in the row-wise $\ell^1$ norm: each $\phi_{ij}(P) = \sum_m \min(P_{im}, P_{jm})$ satisfies $|\phi_{ij}(P) - \phi_{ij}(P')| \le \|P_i - P'_i\|_1 + \|P_j - P'_j\|_1$ because $|\min(a,c) - \min(a',c')| \le |a-a'| + |c-c'|$, and a pointwise minimum of $1$-Lipschitz functions is $1$-Lipschitz, so no differentiability of the $\arg\min$ is required.
For the softmax step we use the oscillation bound. Writing $\sigma$ for the row-wise softmax and $J_r = \operatorname{diag}(P_r) - P_r P_r^\top$ for its per-row Jacobian, every direction $v$ satisfies $\|J_r v\|_1 = \sum_m (P_r)_m\,\lvert v_m - P_r^\top v\rvert \le \operatorname{osc}(v) \le 2\|v\|_\infty$, since the weighted mean $P_r^\top v$ lies within the range of $v$; by the mean-value theorem each perturbed logit row therefore moves the attention row by at most $\|\sigma(z_r) - \sigma(z_r')\|_1 \le 2\|z_r - z_r'\|_\infty$ in $\ell^1$.
Finally, the logits are linear in the query: $z_{im} = x_i W_Q k_m^\top/\sqrt{d_k}$, so a perturbation $\delta^{(l)}$ of the query-side states of rows $i$ and $j$, with the keys held fixed and $\|\delta^{(l)}\|_2$ the larger of the two row perturbations, displaces every logit of those rows by at most $\mathcal{L}_q\|\delta^{(l)}\|_2$, with $\mathcal{L}_q = \|W_Q\|_2 \max_m \|k_m\|_2/\sqrt{d_k}$.
Composing the three bounds over the two rows of the active pair yields~\eqref{eq:rho_decay} with $\gamma = 4\mathcal{L}_q$. No sign or curvature assumption on the perturbation is used. \qed

\begin{remark}
\label{rem:sign}
Bound~\eqref{eq:rho_decay} controls the size of the overlap change, not its sign; we make no claim about its direction.
\end{remark}

\section{Window and Landmark Coupling Bounds}
\label{app:coupling-bounds}

This appendix collects the support-level bounds summarized in Section~\ref{sec:landmarks-coupling}: how the adaptive window controls local coupling, how the landmark channels bound global coupling, and why both are structural rather than learned.

\subsection{Effect on the collapse bound}
The collapse bound of \citet{dong2021attention} is derived under the assumption that $P$ is globally connected: every token participates in a single shared mixing process, and the residual contracts recursively across the entire sequence. DSALT violates this by construction, enforcing hard zeros outside the support $\mathcal{A}(i) = \mathcal{W}(i) \cup \mathcal{L}(i)$, so the dense bound does not transfer to $P^{\mathrm{sparse}}$ and substituting sparse quantities into the dense expression would give an incorrect conclusion. Instead, locally, $P^{\mathrm{sparse}}$ behaves like a set of weakly interacting regions of size about $s = w(i)+k$ (overlapping windows still chain distant regions together, but only over about $L/w$ layers), within which the dynamics reduce to a local attention process of effective length $s$ with maximum attention mass
\begin{equation}
    A^{\max}_{\mathrm{local}} \;\approx\; \frac{1}{s} \;=\; \frac{1}{w(i)+k}.
\end{equation}
Between distant regions information passes through the shared landmarks and through chains of overlapping windows, rather than through a single global average as in dense attention. We do not turn this into a statement about collapse.

\subsection{Window size and collapse mitigation}
The adaptive window $w(i)$ regulates representational coupling. For a sparse pattern with locally bounded window size $w$, the number of positions shared by the rows of two tokens $i$ and $j$ is at most $\mathrm{overlap}(i,j) \le \max(0,\, w - |i-j|)$, since two attention neighborhoods intersect only within their shared receptive field. Over distinct pairs $(i,j)$ drawn uniformly from a sequence of length $L$, only pairs at distance $d=|i-j|<w$ contribute, each an overlap of $w-d$, so
\begin{equation}
    \mathbb{E}[\mathrm{overlap}] \;=\; \binom{L}{2}^{\!-1}\sum_{d=1}^{w-1}(L-d)(w-d) \;\le\; \frac{w(w-1)}{L-1} \;=\; \Theta\!\left(\frac{w^2}{L}\right) \;\xrightarrow[w^2 \ll L]{}\; 0,
\end{equation}
using $\sum_{d=1}^{w-1}(w-d)=w(w-1)/2$ and bounding each $L-d$ by $L$. The expected number of shared positions, and the fraction of about $w/L$ of the window that they represent, therefore become negligible as the sequence grows, and the induced attention-row similarity decays with the same scaling. This is an average over pairs, and it counts shared positions rather than shared mass; $\rho$ is set by the worst pair, and any two tokens closer than $w$ share positions. The constraint $N_{\min}\le w(i)\le N_{\max}$ keeps every window, and hence this overlap, within fixed bounds. The intent of the design is that tokens which need little context use short windows and tokens which need more use long ones; we did not measure how the learned windows are distributed across tokens.

\subsection{Landmark tokens and global coupling}
The landmark tokens introduce $k$ additional non-zero entries per row, which act as global channels for long-range flow. For two tokens $i<j$ whose windows are disjoint, rows $P_i, P_j$ interact only through the landmark positions $p\le i$: each of them lies in $\mathcal{L}(j)$, and in the row of $i$ either as a landmark ($p\in\mathcal{L}(i)$) or inside the window ($p\in\mathcal{W}(i)$). Call $\mathcal{K}$ this set and $\kappa=|\mathcal{K}|\le k$ its size (in our implementation the landmark set is common to all queries, so $\kappa$ reaches $k$ once $i$ is past every landmark); then $\langle P_i,P_j\rangle=\sum_{m\in\mathcal{K}}P_{im}P_{jm}$ is supported on those $\kappa$ positions alone. Under a two-sided weight bound $P_{im}\in[(1-\varepsilon)/s,(1+\varepsilon)/s]$ on the support, for two rows with supports of the same size $s$, $\varepsilon\in[0,1)$, the inner product obeys $\langle P_i,P_j\rangle\le\kappa(1+\varepsilon)^2/s^2$ while $\|P_i\|_2^2\ge(1-\varepsilon)^2/s$, giving
\begin{equation}
    \label{eq:cosine_sim}
    \mathrm{sim}(P_i, P_j)
    = \frac{\langle P_i, P_j \rangle}{\|P_i\|_2 \|P_j\|_2}
    \;\le\; \left(\frac{1+\varepsilon}{1-\varepsilon}\right)^{\!2} \frac{\kappa}{s}
    \;\le\; \left(\frac{1+\varepsilon}{1-\varepsilon}\right)^{\!2} \frac{k}{w(i)+k}.
\end{equation}
In the exactly-uniform case $\varepsilon=0$ this is $\mathrm{sim}(P_i,P_j)=\kappa/s\le k/(w(i)+k)$, and with $N_{\min}=64$ and $k=32$ the bound gives $\mathrm{sim}(P_i,P_j)\le1/3$ even under worst-case alignment $\kappa=k$, and $1/9$ at $w=N_{\max}$.

\paragraph{Scope of the bound.}
This control holds within the near-uniform regime of the weight bound; it is not a bound for arbitrary attention distributions. If attention mass were free to concentrate entirely on the shared landmarks, two rows could be made highly similar despite disjoint windows. The weight bound rules this out: by keeping weights within a bounded multiple of uniform on the support, no single shared landmark can dominate a row, so the shared-support contribution stays of order $\kappa/s$. Trained DSALT models are more selective than this: their attention entropy is lower than the dense baseline's (Section~\ref{sec:results-secondary}), so the weight bound is an idealization and describes the near-uniform regime rather than the trained weights.

\begin{remark}[Structural versus learned suppression]
\label{rem:structural-suppression}
The bound above is a statement about \emph{support}: distant rows share at most $\kappa\le k$ coordinates, and under the weight bound this caps their similarity. Dense attention has no such structural cap: softmax positivity gives every pair of rows full shared support over the causal prefix, so any residual coupling is suppressed only to the extent the learned weights make it small, never to zero. DSALT instead enforces hard zeros outside $\mathcal{A}(i)$. This is the qualitative distinction; its quantitative effect on the contraction rate is the per-layer $\rho$ measured in Section~\ref{sec:results}.
\end{remark}

\section{Mass on the Landmark Channel}

\paragraph{Mixing at two scales.}
If every weight on the support $s=w+k$ is within a factor $1\pm\varepsilon$ of uniform, each row puts at most $\tau=(1+\varepsilon)k/s$ of its mass on landmarks. A token therefore mixes with its neighbourhood at rate about $w/s$ and with the distant context at rate about $k/s$ (Lemma~\ref{lem:quarantine}, Appendix~\ref{app:quarantine}). This slows the flow of distant information without cutting it off, since a token that becomes a landmark can be read by every later token.

\subsection{Lemma~\ref{lem:quarantine} (Per-Layer Mass Quarantine) and its proof}
\label{app:quarantine}

\begin{lemma}[Per-Layer Mass Quarantine]
\label{lem:quarantine}
Suppose each row of $P^{\mathrm{sparse}}$ is supported on its window $\mathcal{W}(i)$ and at most $k$ landmarks $\mathcal{L}(i)$, with $s=w+k$, and its weights on the support lie in $[(1-\varepsilon)/s,(1+\varepsilon)/s]$ for some $\varepsilon\in[0,1)$. Then every row decomposes as a convex combination
\[
    P_i \;=\; (1-\tau_i)\,\mu_i^{\mathrm{loc}} + \tau_i\,\mu_i^{\mathrm{lmk}},
    \qquad
    \tau_i \;=\; \sum_{j \in \mathcal{L}(i)} P_{ij} \;\le\; \frac{(1+\varepsilon)k}{s} \;=:\; \tau,
\]
where $\mu_i^{\mathrm{loc}}$ is a probability distribution supported on the local window $\mathcal{W}(i)$ and $\mu_i^{\mathrm{lmk}}$ one supported on the landmark set $\mathcal{L}(i)$. Consequently, in the residual-free composition, the coefficient mass that the depth-$D$ representation of any token assigns to aggregation paths traversing at least one landmark edge is at most
\[
    1 - (1-\tau)^{D} \;\le\; D\,\tau \;=\; \frac{(1+\varepsilon)\,k\,D}{s}.
\]
\end{lemma}

\begin{proof}
The row bound is immediate from the weight bound: $\mathcal{L}(i)$ contains at most $k$ entries, each of weight at most $(1+\varepsilon)/s$, and the decomposition renormalizes the window and landmark parts of the row. For the composition, expand the entries of the product $P^{(D)}\cdots P^{(1)}$ over aggregation paths $(m_D, m_{D-1}, \ldots, m_0)$: the coefficient of each path factorizes into per-layer row entries, and at every layer the row at the current node places total weight at most $\tau$ on landmark edges, so the mass of paths that avoid landmark edges at every layer is at least $(1-\tau)^{D}$. The complement gives the first bound, and $1-(1-\tau)^{D} \le D\tau$ is Bernoulli's inequality. With $k=32$ and $w$ between $64$ and $256$, $\tau\ge0.11$, so at $48$ layers the bound exceeds $0.99$: it describes one layer or a few, not the full depth of our models.
\end{proof}

In classical spectral terms the same structure reads as intra-block conductance bounded away from zero (dense connectivity over $\mathcal{W}(i)$) against inter-block conductance of order at most $k/s$, via the Cheeger inequalities~\citep{chung1997spectral}, $h(G)^2/2\le\mathrm{gap}(P)\le2h(G)$, whose upper side caps the gap when the inter-block conductance is small; we use that reading only as a graph-level analogy, since it concerns the undirected interaction graph rather than the spectrum of the causal operator.

\section{Supplementary Figures}
\label{app:figures}

\begin{figure}[H]
    \centering
    \includegraphics[width=0.6\linewidth]{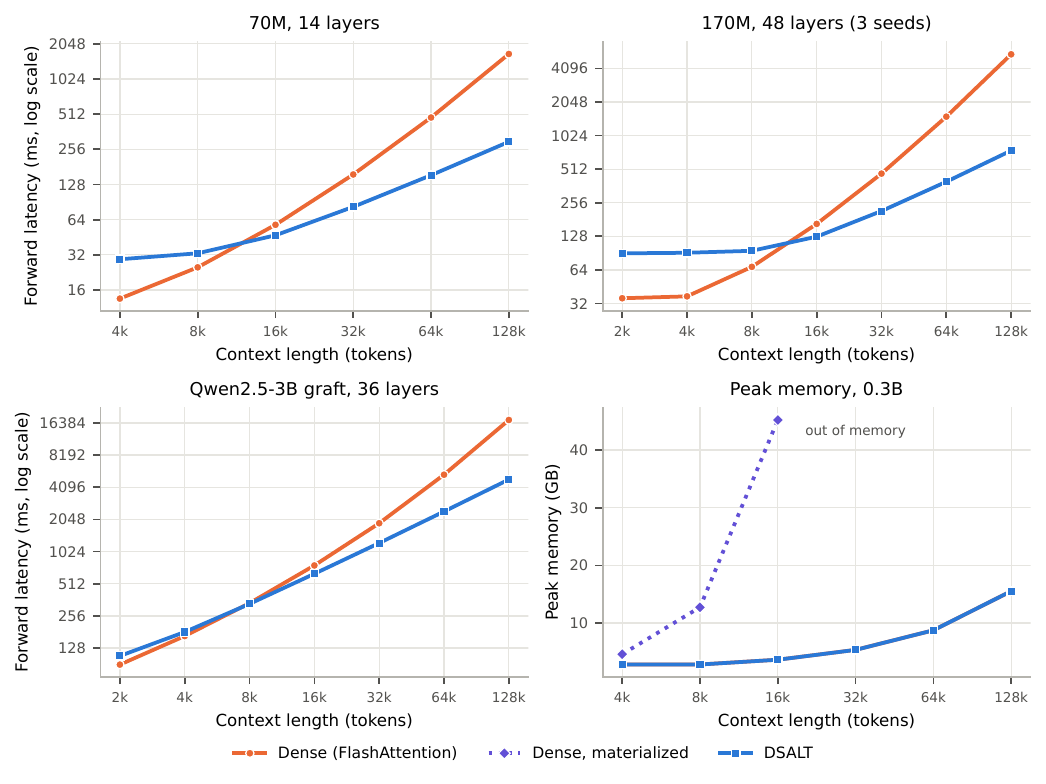}
    \caption{First three panels: forward latency against context length (both axes logarithmic) for DSALT and the FlashAttention dense baseline; for the $48$-layer model, lines are the mean over three seeds. DSALT is faster from $16{,}384$ tokens on, and $3.6$ to $7.3\times$ faster at $131{,}072$ tokens. Bottom right: peak memory on the $0.3$B model. DSALT and FlashAttention overlap (both linear in $L$); attention that materializes the full matrix grows quadratically and runs out of memory at $32{,}768$ tokens.}
    \label{fig:latency}
    \label{fig:memory}
\end{figure}

\begin{figure}[H]
    \centering
    \includegraphics[width=0.8\linewidth]{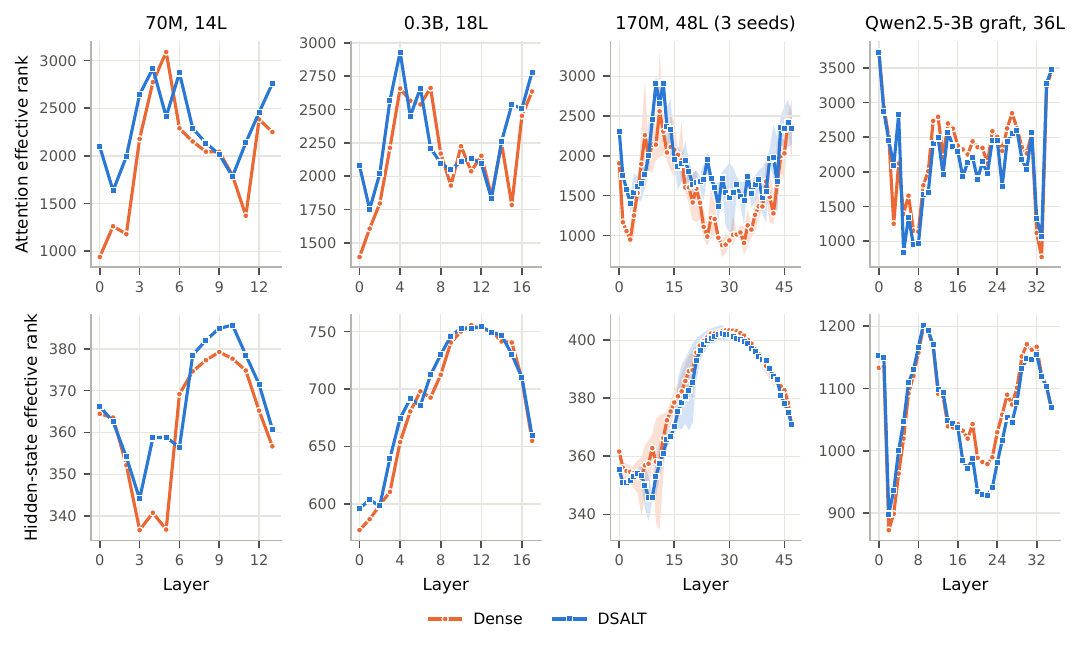}
    \caption{Effective rank in every layer: attention matrix (top) and hidden states (bottom). For the $48$-layer model, lines are the mean over three seeds and bands the range across seeds. The attention rank is higher for DSALT on the from-scratch models ($+16\%$, $+6\%$, and $+20.8\pm3.5\%$ in the mean over layers) and does not separate on the graft. The hidden-state rank is essentially the same for both operators at every layer.}
    \label{fig:eff_rank}
\end{figure}

\begin{figure}[H]
    \centering
    \includegraphics[width=0.8\linewidth]{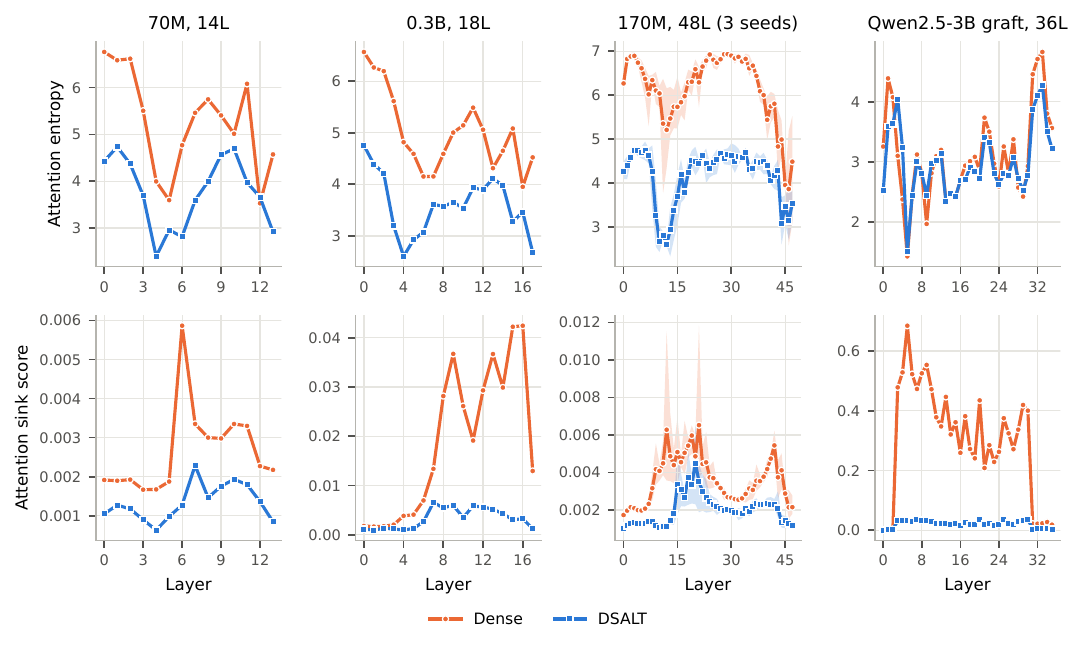}
    \caption{Attention entropy (top) and attention-sink score (bottom) in every layer; for the $48$-layer model, mean and range over three seeds. DSALT has lower entropy and lower sink usage on the from-scratch models; on the graft the sink score separates and the entropy does not. The sparse controls reach the same low values (Section~\ref{sec:results-secondary}), so these are signatures of a restricted support.}
    \label{fig:attn_entropy_sink}
\end{figure}

\end{document}